\documentclass[a4paper, amsfonts, amssymb, amsmath, reprint, showkeys, nofootinbib, twoside, superscriptaddress]{revtex4-2}
\usepackage[pdftex, pdftitle={Article}, pdfauthor={Author}]{hyperref}
\usepackage[margin=0.75in]{geometry}

\usepackage{graphicx} 
\graphicspath{ {Figures/} }
\usepackage{epstopdf}
\usepackage{caption}
\usepackage{amsmath}
\usepackage{amsfonts}
\usepackage{amssymb}
\usepackage{bm}
\usepackage{hyperref}
\usepackage{color}
\usepackage{url}
\usepackage{color}
\usepackage{algorithmic}
\usepackage{bbm}
\usepackage{booktabs}
\usepackage{array}
\usepackage[table]{xcolor}
\usepackage{placeins}
\usepackage{mathtools}

\newcommand{\mc}{\mathcal}

\newcommand{\Mplus}{\prescript{+\!\!}{}{M}}
\newcommand{\Mminus}{\prescript{-\!\!}{}{M}}
\newcommand{\Mplusminus}{\prescript{\pm\!\!}{}{M}}

\newcommand{\jpsReplaced}[1]{}

\begin{document}
\title{Modeling Unseen Data with Structural Curvature Decomposition Generates Accurate Predictions of Gene Expression in Diverse Contexts}
\date{\today}
\author{Jason Z. Kim}
    \email[Correspondence: ]{jk2557@cornell.edu}
    \affiliation{Department of Physics, Cornell University, Ithaca, NY 14853, USA}
\author{Nicolas Perrin-Gilbert}
    \affiliation{Sorbonne Université, CNRS, Institut des Systèmes Intelligents et de Robotique, ISIR, F-75005 Paris, France}
\author{Erkan Narmanli}
    \affiliation{Inserm U1330, Institut Curie Research Center, PSL University, Paris, France}
    \affiliation{Department of Translational Research, Institut Curie Research Center, PSL University, Paris, France}
\author{Alexandre Lanau}
    \affiliation{Inserm U1330, Institut Curie Research Center, PSL University, Paris, France}
    \affiliation{Department of Translational Research, Institut Curie Research Center, PSL University, Paris, France}
\author{Philippe Martin}
    \affiliation{Inserm U1330, Institut Curie Research Center, PSL University, Paris, France}
    \affiliation{Department of Translational Research, Institut Curie Research Center, PSL University, Paris, France}
\author{Christopher R. Myers}
    \affiliation{Department of Physics, Cornell University, Ithaca, NY 14853, USA}
    \affiliation{Center for Advanced Computing, Cornell University, Ithaca, NY 14853, USA}
\author{Itai Cohen}
    \affiliation{Department of Physics, Cornell University, Ithaca, NY 14853, USA}
    \affiliation{Kavli Institute at Cornell for Nanoscale Science, Cornell University, Ithaca, NY 14853}
\author{Joshua J. Waterfall$^{\star}$}
    \email[Correspondence (co-senior author): ]{joshua.waterfall@curie.fr}
    \affiliation{Inserm U1330, Institut Curie Research Center, PSL University, Paris, France}
    \affiliation{Department of Translational Research, Institut Curie Research Center, PSL University, Paris, France}
\author{James P. Sethna$^{\star}$}
    \email[Correspondence (co-senior author): ]{jps6@cornell.edu}
    \affiliation{Department of Physics, Cornell University, Ithaca, NY 14853, USA}

\begin{abstract}
Natural systems with emergent behaviors often organize along low-dimensional and nonlinear manifolds of high-dimensional spaces.  For example, despite the tens of thousands of genes in the human genome, the principled study of genomics is fruitful because cells rely on coordinated gene programs that result in lower dimensional phenotypes. To uncover this organization from data, many nonlinear dimensionality reduction techniques construct models by preserving structure in the measured high-dimensional data along low-dimensional spaces. However, the nonlinearities can produce excess distortions that lead to model parameters that are difficult to interpret, and to inaccurate predictions for new out-of-distribution (OOD) data from previously unseen conditions. We address these limitations through a process we term Structural Curvature Decomposition (SCD). SCD produces a mathematically complete decomposition of all distortions in dimensionality reduction, and selectively regularizes them to model and extrapolate the structure of not only the data, but also of the underlying physical processes that generate the data for accurate OOD prediction. To demonstrate its utility, we apply SCD on single-cell RNA sequencing (scRNA-seq) and bulk RNA-seq datasets for development, cell differentiation, and cancer gene expression, and find that SCD outperforms other methods in predicting gene expression profiles in unseen conditions and time points, and more importantly it provides consistent latent embeddings that preserving both local and global structure, and recovers known single-gene and gene program drivers. Broadly, we anticipate that applying SCD to data-driven models will enable more robust, predictive, and generalizable models in any high-dimensional system with emergent low-dimensional behavior.
\end{abstract}
\maketitle

\jpsReplaced{Recent work modeling cancer gene expression~\cite{kim2024gammaFIXED}, hippocampal cognitive maps~\cite{kim2026hippocampus}, and the landscape of quantum materials~\cite{OmriJasonDebanjan} has leveraged deep neural autoencoders and differential geometry to build quantitative and interpretable low dimensional models of high dimensional data by selectively regularizing curvatures in neural representations. Here we present a unifying framework for the complete mathematical decomposition and regularization of all curvatures in deep neural networks: Structural Curvature Decomposition (SCD). We demonstrate that SCD improves out-of-distribution (OOD) prediction by quantitatively modeling and extending interpretable physical processes in four datasets:}
In this study, we fully develop a method of generating quantitative and interpretable low-dimensional models from high-dimensional data. To do so, we introduce Structural Curvature Decomposition (SCD), which decomposes and regularizes all of the nonlinearities of deep neural networks (DNNs). We demonstrate the power of our method by generating accurate, interpretable, and predictive three-dimensional models for three important gene expression data sets:
hematopoiesis \cite{weinreb2020lineage}, pancreatic endocrinogenesis \cite{bastidas2019comprehensive}, and cancer \cite{weinstein2013cancer,lonsdale2013genotype,wilks2021recount3}.

Many natural systems with high dimensional states give rise to emergent behaviors that can be described using low dimensional models \cite{kauffman1969metabolic,gardner2022toroidal,rizvi2017single,cunningham2014dimensionality,heimberg2016low,transtrum2014model}. Successful models explain the data using a few interpretable dimensions and make accurate predictions along those dimensions on new OOD data \cite{teoh2020visualizing,quinn2019visualizing,lahnemann2020eleven,lotfollahi2019scgen,kedzierska2025zero,chari2023specious}. Linear methods such as PCA model the measured data as linear subspaces \cite{pearson1901liii}, but many emergent behaviors are nonlinear such that linear models often fail to generalize. To capture this nonlinearity, methods such as UMAP and autoencoders learn nonlinear embeddings with a few \textit{latent} dimensions \cite{kingma2013auto,mcinnes2018umap,van2008visualizing,lopez2018deep,higgins2016beta,kingma2019introduction,moon2017phate,becht2019dimensionality,coifman2006diffusion,belkin2003laplacian,scholkopf1997kernel,williams2000connection}, but this nonlinearity can add excess distortion to the model parameters and hinder their ability to generalize \cite{kobak2021initialization,arvanitidis2017latent,chari2023specious}. 

Recent progress in information geometry~\cite{QuinnATMS22} has shown that complex nonlinear multiparameter models in science yield manifolds in behavior space that are remarkably thin and flat, with a hierarchy of widths and curvatures that allow one to capture the important behaviors with simpler models. We conjecture that natural complex systems also have these emergent behaviors, motivating us to use DNNs to flexibly fit these behaviors, but to develop SCD to enforce low curvatures on the resulting manifolds.

We are not the first to use tools from
differential geometry to better reflect the structure of data in the latent spaces of deep neural autoencoders \cite{arvanitidis2017latent,acosta2023quantifying,lee2023explicit,chadebec2022geometric,lee2022regularized,davidson2018hyperspherical,bose2020latent,huh2023isometric,yang2024improving,mosinski2023ae,skopek2019mixed,mathieu2019continuous,cho2023hyperbolic,o1983semi,rifai2011contractive,rifai2011higher,peebles2020hessian,gropp2020isometric}. The hypothesis is that many emergent behaviors organize along geometrically consistent nonlinear structures, so learning latent embeddings while regularizing distortions---or \textit{curvatures} \cite{lee2018introduction,o1983semi}---should better capture that structure and generalize. Such approaches incorporate metrics and curvatures of the decoder \cite{arvanitidis2017latent,chadebec2022geometric,lee2022regularized,acosta2023quantifying,lee2023explicit}, encoder \cite{rifai2011contractive,rifai2011higher,peebles2020hessian}, and metrics of both the encoder and decoder \cite{gropp2020isometric}, each capturing part of the distortion. However, deep neural networks are universal function approximators \cite{hornik1989multilayer} where reducing one type of distortion can exacerbate others to overfit the training data and generalize poorly. Penalizing all distortions uniformly, however, doesn't allow us to isolate the natural curvatures of the data. Hence, given a specific problem structure, we seek a complete and interpretable decomposition of all curvatures to fully account for and isolate emergent nonlinearity.

Here we provide such a decomposition through SCD that decomposes all neural network curvatures into components that do not change under the symmetries of the problem (\textit{invariant}), and are physically interpretable \cite{frankel2004geometry,lee2000introduction,fulton2013representation,landau2012theory}. SCD then differentially regularizes these components directly in the network loss function to train geometrically consistent representations. We find that SCD makes consistently better local and global OOD predictions in three datasets spanning multiple species, biological processes, data types (single-cell \textit{versus} bulk), and prediction variables \cite{weinreb2020lineage,bastidas2019comprehensive,weinstein2013cancer,lonsdale2013genotype,norman2019exploring} compared to existing methods \cite{kingma2013auto,mcinnes2018umap,van2008visualizing,lopez2018deep,higgins2016beta,lee2023explicit,balasubramanian2002isomap,wang2021understanding}. We discuss SCD here in the context of deep neural network autoencoders, but the same methods should be valuable in other contexts in physics, engineering, and biology. SCD is a general purpose tool to extract simple emergent models out of high-dimensional data.

\begin{figure*}[!ht]
\begin{center}
\includegraphics[width=\textwidth]{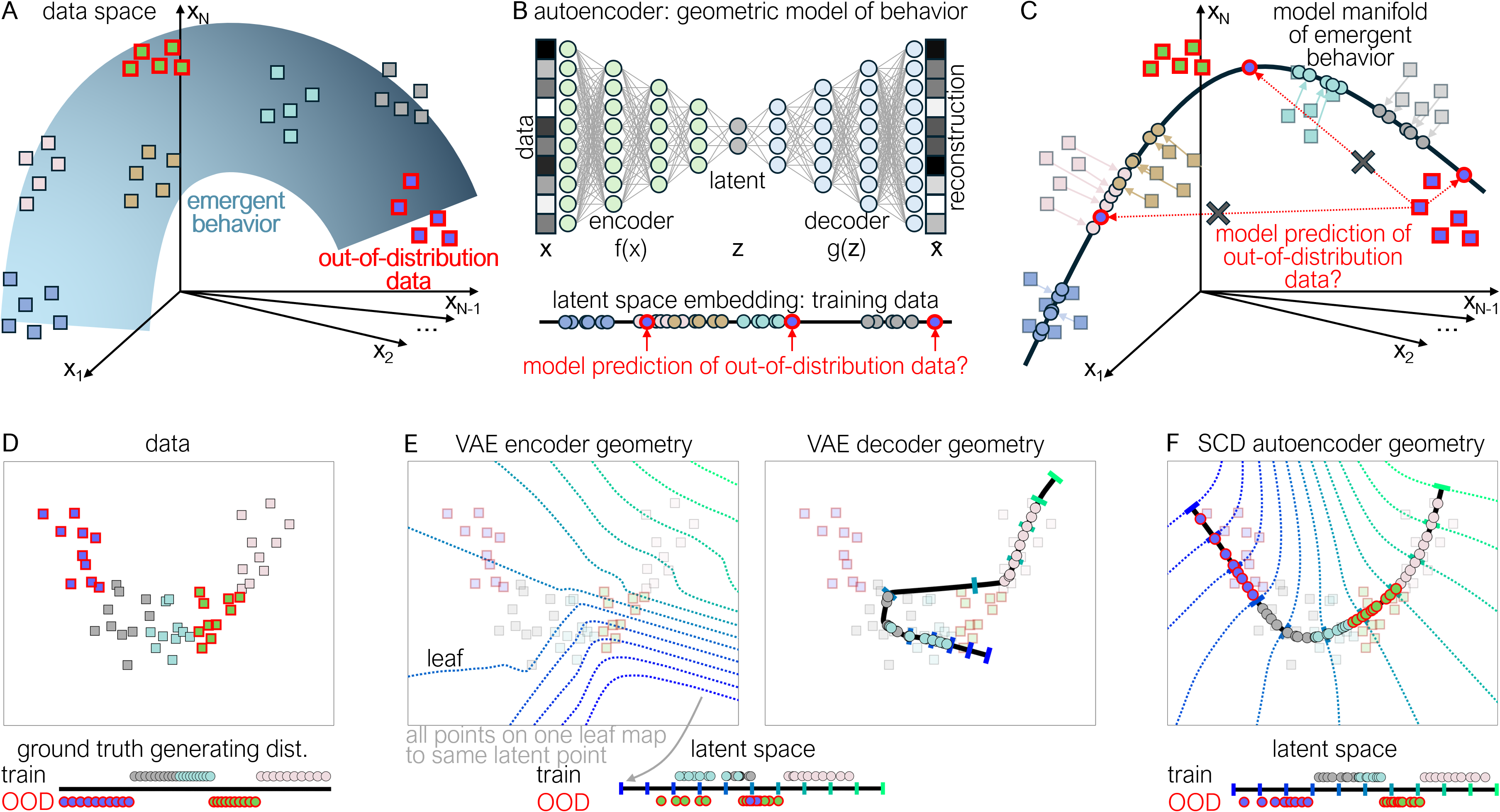}
\caption{\textbf{Predicting OOD by regularizing the curvature and coherence of deep encoders and decoders}. Panels (A-C) are schematics; panels (D-F) are implementations of a traditional VAE and our SCD on manufactured data.(\textbf{A}) Schematic of data (colored squares) organized along a low-dimensional nonlinear direction of emergent behavior. (\textbf{B}) Generic autoencoder (top) that reconstructs data by projecting it to and from a low-dimensional latent space (bottom) that can embed new OOD data (red points). (\textbf{C}) Schematic of the autoencoding process: the decoder defines the low-dimensional model manifold (black line), the encoder maps points to the latent space (colored arrows), and both define predictions on new OOD data (red arrows). Poor OOD predictions (E and F), characteristic of traditional VAEs with low-dimensional latent spaces, are schematically shown as long arrows, as opposed to the desired short arrow model prediction. (\textbf{D}) 
We add noise to data along a 1D quadratic curve in a 2D data space
where OOD points have red borders (top), and the true coordinates of all points along the curve (bottom). (\textbf{E}) Plot of the actual VAE encoder geometry comprising level sets (top left: leaves, dashed lines) where points on each leaf map to the same point in the latent space (bottom), and of the decoder model manifold through the data (top right, black line) where the colored ticks indicate evenly-spaced latent space points. Note the erratic leaves, the curved model manifold that fails to pass through the OOD points, and the failed latent space model predictions. (\textbf{F}) Encoder and decoder geometries (top) and latent space (bottom) for SCD that tames the encoder (dashed lines), decoder (black line), and their agreement, to generate more accurate OOD predictions.}
\label{fig:figure1}
\end{center}
\end{figure*}

\section{Structural Curvature Decomposition: Toy models and applications to gene expression}

In this section we introduce the geometry of DNN -- generated fits of high-dimensional data. In parts~A and~B 
we illustrate the geometry using toy models with low-dimensional latent spaces (giving one and two-parameter emergent models) and low-dimensional behavior spaces. In parts~C, D, and~E
we apply our method to gene expression data sets to predict future time evolution hematopoiesis, cell fate prediction in endocrinogenesis, and breast-cancer severity prediction. 

\subsection{Modeling OOD as geometry}
\label{subsec:ModelingOOD}
We hypothesize that many emergent behaviors manifest along low-dimensional nonlinear directions (Fig.~\ref{fig:figure1}A, blue surface). We seek to model this behavior from data (squares with black border) along interpretable coordinates and make accurate predictions on OOD samples (squares with red border). Many approaches use an autoencoder (Fig.~\ref{fig:figure1}B, top) with a low-dimensional latent space (bottom) to model the behavior by mapping data to (encoder, Fig.~\ref{fig:figure1}C, red arrows) and from (decoder) the latent space onto a low-dimensional manifold (black curve) to fit the data.

The accuracy of OOD prediction relies on the geometry of the encoder, decoder, and their agreement. To build intuition, we generate noisy data along a 1D quadratic curve in a 2D data space (Fig.~\ref{fig:figure1}D, top), plot their true position on the curve (bottom), and treat the points with red borders as OOD. Then, we train a variational autoencoder (VAE) with a 1D latent space and plot the geometry of the encoder (Fig.~\ref{fig:figure1}E, left), decoder (right), and latent space (bottom). The order of the data in the latent space deviates dramatically from the ground truth. To understand why, we observe that the encoder \textit{leaves} (also known as \textit{fibers}), which are submanifolds of the data space that map to the same latent space point, are distorted (Fig.~\ref{fig:figure1}E, left, dashed lines). Further, the decoder manifold distorts to pass through the data in the incorrect order (Fig.~\ref{fig:figure1}E, right). Finally, the point of intersection between the encoder leaf and decoder manifold does not autoencode to the same point, making incoherent predictions even on the manifold. In contrast, a model trained using SCD better preserves the natural geometry of the data and makes more accurate OOD predictions compared to ground truth (Fig.~\ref{fig:figure1}F).

\begin{figure*}[!ht]
\begin{center}
\includegraphics[width=\textwidth]{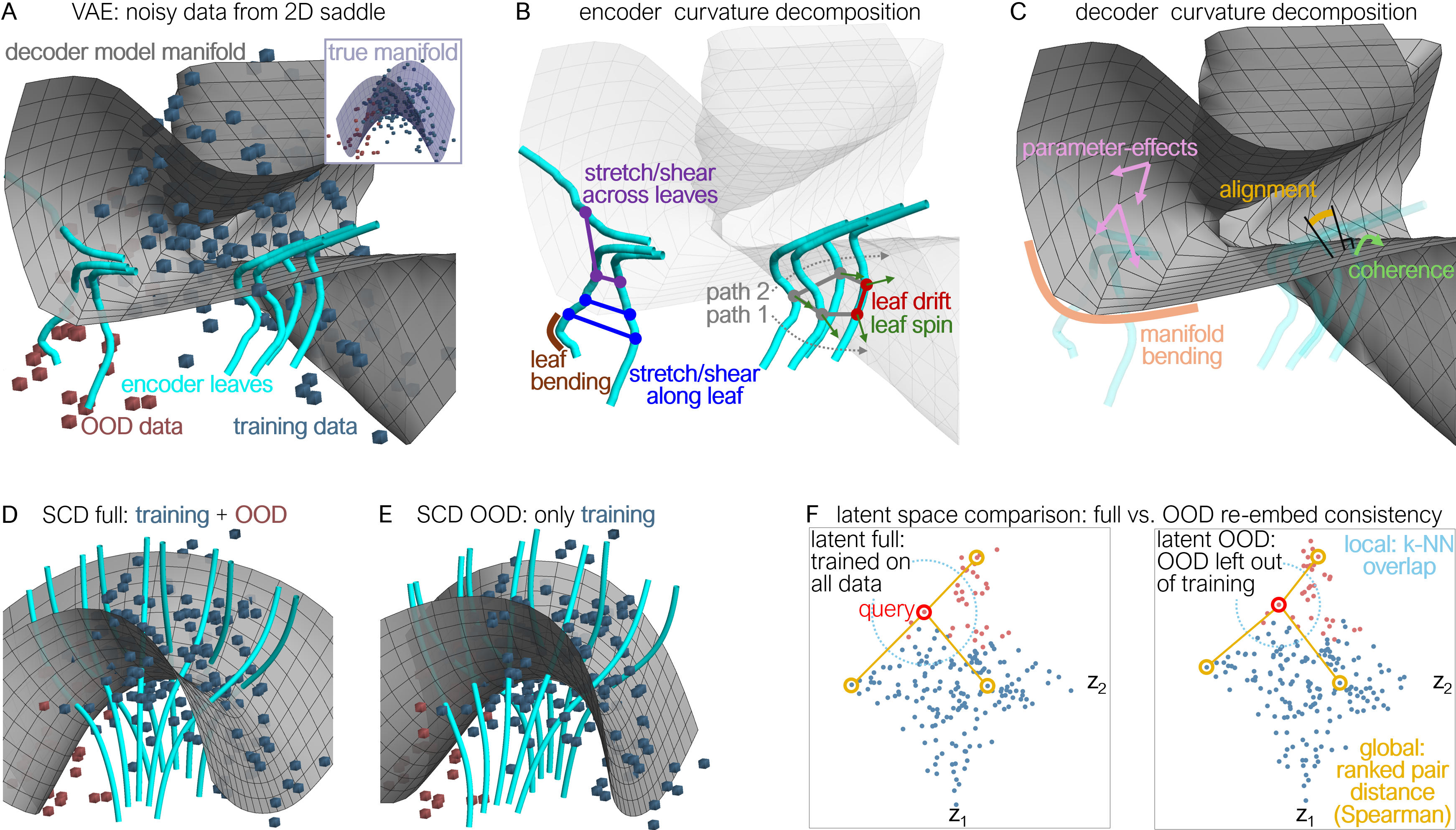}
\end{center}
\caption{\textbf{Decomposing curvatures of encoder and decoder representations on structured subspaces}. (\textbf{A}) Plot of training (dark blue points) and OOD (red points) data generated by adding noise to randomly scattered points on a saddle (blue inset), with the decoder manifold (2D gray surface) and encoder leaves (teal lines) of a VAE trained on the training data. (\textbf{B}) SCD of the encoder curvatures into 5 components: leaf bending (brown), stretching and shearing of the pushforward metric along (blue) and across (purple) leaves, spin of the Jacobian across leaves (green), and drift along a leaf between two different paths across leaves (red). (\textbf{C}) SCD of the decoder curvatures into 2 components: manifold bending (orange) and parameter-effects (pink), along with the encoder-decoder agreement at the leaf-manifold intersection (coherence, green) and their derivatives (alignment, gold). (\textbf{D}) Data, decoder manifold, and encoder leaves of SCD trained on both the training and OOD data (full), and (\textbf{E}) only on the training data (OOD). (\textbf{F}) Plot of the full (left) and OOD (right) SCD latent spaces displaying good OOD re-embedding consistency. Between the two models for each point, we quantify local consistency as the overlap fraction between its K-nearest neighbors (K-NN overlap, light blue), and global consistency as the rank correlation of  its pairwise distances to all other points (Spearman correlation, gold).}
\label{fig:figure2}
\end{figure*}

\subsection{Structural Curvature Decomposition}
\label{subsec:StructuralCurvatureDecomposition}

We introduce SCD for autoencoders (Fig.~\ref{fig:figure2}A) with synthetic data from adding noise to a 2D saddle (blue inset). We train a VAE with a 2D latent space on the training data (blue cubes) and not the OOD data (red cubes), producing distorted encoder leaves (teal curves) and decoder manifold (gray surface).

The symmetries allow the encoder curvature to be decomposed into five representations
with clear physical meanings  (Fig.~\ref{fig:figure2}B). \textit{Leaf bending} (brown), describes how much the individual leaves bend. \textit{Stretch/shear across} and \textit{along} leaves (purple, blue) describe the gradient of the spacings between leaves as we move parallel and perpendicular to the current point on the leaf. \textit{Leaf drift} (red) and \textit{leaf spin} (green) describe changes along a leaf and changes in the frame of reference when moving from the same starting to the same ending leaf on two different paths. These five curvatures together control the squares of all the curvatures of the Hessian; we define their squared magnitudes such that an equally weighted sum suppresses all second-derivative curvatures of the encoder equally.

The decoder is a familiar latent-space coordinate system on the prediction manifold in data space. Our methods decompose its 
curvature into two representations (Fig.~\ref{fig:figure2}C). \textit{Manifold bending} (orange) describes how much the manifold bends (the familiar extrinsic curvature), and \textit{parameter-effects} (pink) describes distortions in the parameterization such as stretch, shear, and rotation (the less-familiar parameter-effects curvature). Their squared magnitudes suppress the squared decoder curvatures equally, but generally we shall want to strongly suppress the parameter effects curvature while controlling a modest extrinsic curvature to optimally balance fitting the data vs.~making good model predictions. 

We also regularize disagreement between the encoder and decoder. \textit{Coherence} (light green) describes changes between the point of intersection of a leaf with the model manifold and where that point autoencodes. \textit{Alignment} (gold) describes how perpendicular a leaf is to the manifold.

SCD selectively regularizes these quantities to better capture and extend the data geometry. Fig.~\ref{fig:figure2}D shows the decoder manifold trained with SCD on the full data set. It bends gently to recover the true saddle, and the encoder leaves bend gently, are spaced regularly along and between leaves, and stay perpendicular to the manifold. Fig.~\ref{fig:figure2}E illustrates the test we will use to evaluate the ability to predict out-of-distribution (OOD) data. We use SCD using the same hyperparameters without the OOD data points, and recover essentially the same saddle and leaf structure.

Because we lack ground truth in real applications, for any model type, we use its latent space of the full model as a proxy (Fig.~\ref{fig:figure2}F, left). For the OOD model of the same type and hyperparameters (right), we define two measures of accuracy. For each OOD point, the local \textit{K-NN overlap} (light blue) is the fraction of its shared k-nearest neighbors between the two embeddings, and the global \textit{Spearman rank} (gold) is the rank correlation in a 1M subsampling of the pairwise distances in the full and OOD-predicted embeddings. In each of our applications, we shall use these two benchmarks to compare SCD with diverse other methods used for dimensionality reduction.

\begin{figure*}[!ht]
\begin{center}
\includegraphics[width=\textwidth]{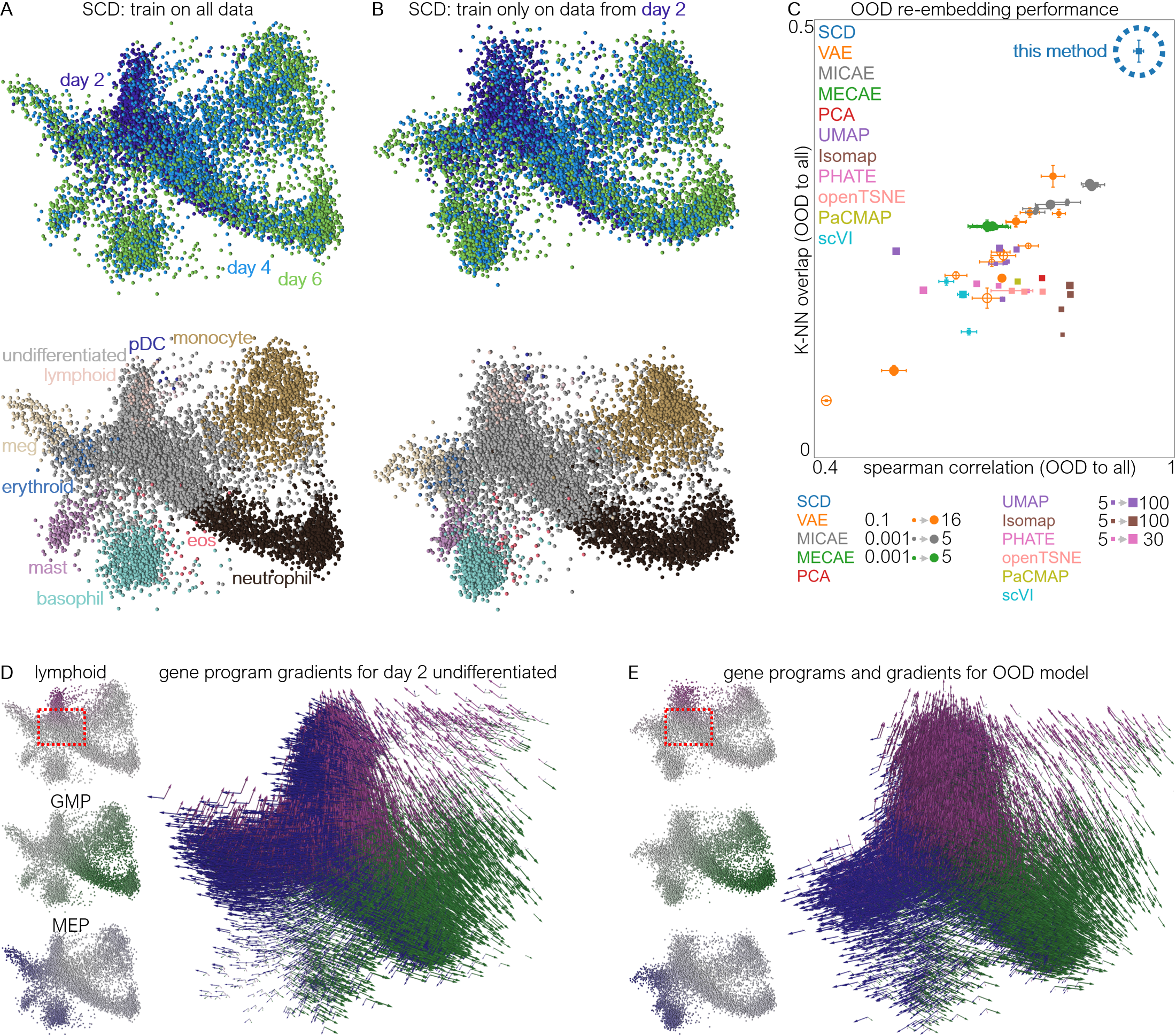}
\end{center}
\caption{\textbf{OOD prediction of developmental time for hematopoiesis}. (\textbf{A}) Plots of the 3D SCD latent space trained on the training and OOD scRNA-seq data from days 2, 4, and 6 \cite{weinreb2020lineage}, colored by day (top) and cell type (bottom). Here meg is megakaryocyte and eos is eosinophil, (\textbf{B}) Plots of the 3D SCD latent space trained only on data from day 2, preserving the structure across days (top) and cell types (bottom). (\textbf{C}) Quantitative benchmarks of the local (K-NN) and global (Spearman) OOD re-embedding consistency for different methods across wide ranges of hyperparameters (10 repetitions each). (\textbf{D}) Coloring the latent space by gene program score for lymphoid (purple), Granulocyte-Monocyte Progenitors (GMP, green) and Megakaryocyte-Erythroid Progenitors (MEP, blue), and the gradients of those scores in the latent space (vector fields) for the full SCD model and (\textbf{E}) the OOD SCD model.}
\label{fig:figure3}
\end{figure*}


\subsection{Future Time Prediction in Hematopoiesis}
\label{subsec:Hematopoiesis}
We first model scRNA-seq data during the production of blood cells, or hematopoiesis \cite{weinreb2020lineage}. Hematopoietic progenitor and differentiated cells were sequenced on three days (days 2, 4, and 6), and annotated as 11 different cell types. Fig.~\ref{fig:figure3}A shows the latent-space coordinates of our SCD autoencoder trained with the full data set, colored showing the differentiation progression across days (top) and the resulting cell types (bottom). Fig.~\ref{fig:figure3}B describes our SCD autoencoder trained (with the same hyperparameters) solely on the data from day 2, but then predicting the embedding positions of the subsequent four days, as the cells differentiate. We find the later days reimbed almost identically to the original full embedding, both in time (top) and in cell type (bottom).
Fig.~\ref{fig:figure3}C shows that our model significantly outperforms a diverse set of other methods, comparing their full-data-set analysis to their predicted embedding of the subsequent OOD-day data points. Each of the methods is tested with 10 replicates each and allowing them a full range of hyperparameters. We use two benchmarks, measuring the K-NN overlap for $K=50$ nearest neighbors and the  Spearman correlation of all pairwise distances in the full and OOD-predicted embeddings. We find that SCD outperforms all other tested methods at both metrics for any hyperparameter setting.

To understand the emergent behaviors 
geometrically modeled by SCD, we color the points by the sum of the predicted expression of three different gene sets associated with hematopoiesis: lymphoid, granulocyte-monocyte progenitors (GMP) and megakaryocyte-erythroid progenitor (MEP) \cite{paul2015transcriptional,pronk2007elucidation} (Fig.~\ref{fig:figure3}D left, see Methods). We find that SCD separates cells in our embedding along these three differentiation programs \cite{weinreb2020lineage}.

\begin{figure*}[!ht]
\begin{center}
\includegraphics[width=\textwidth]{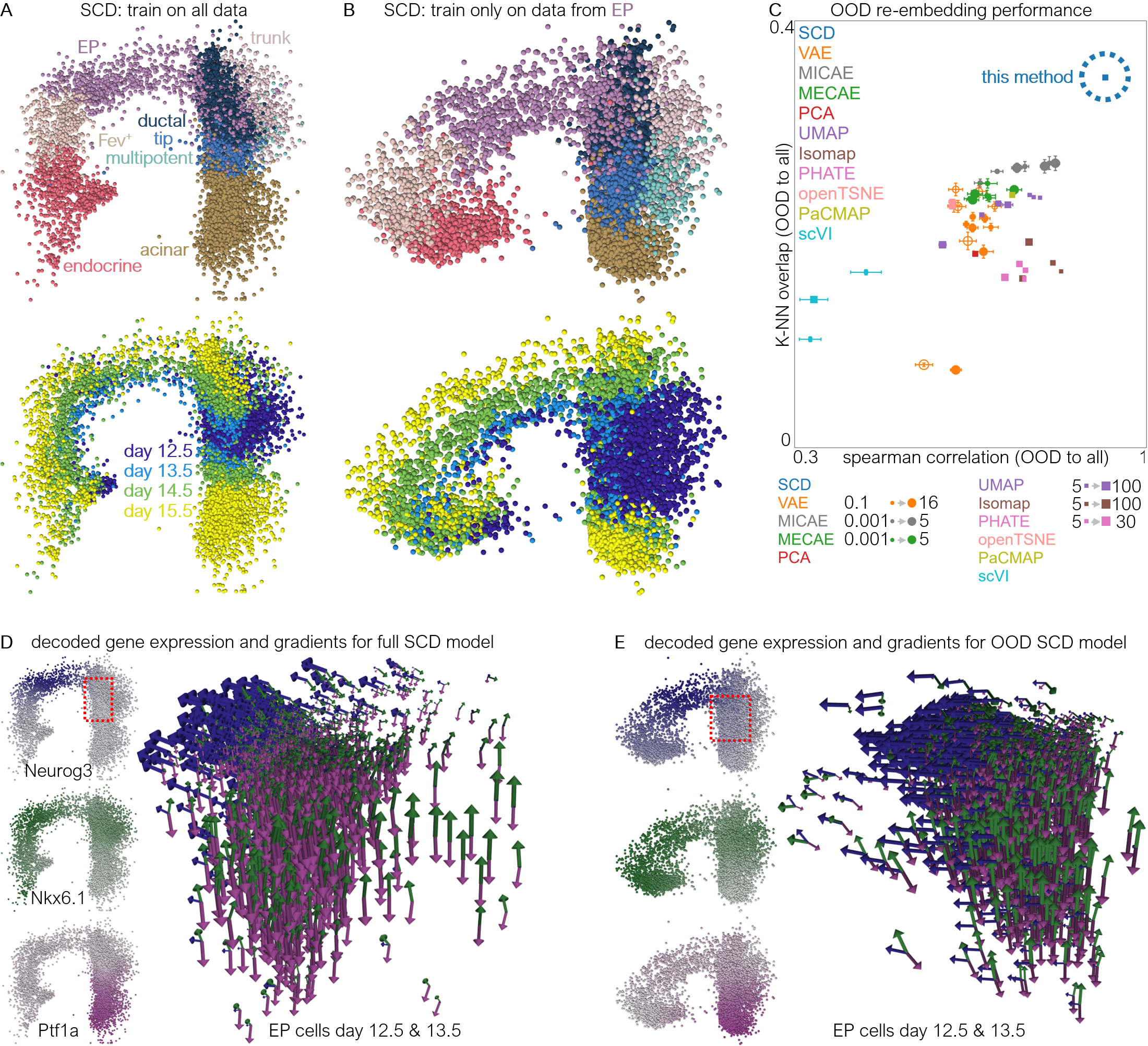}
\end{center}
\caption{\textbf{OOD prediction of cell fate from pancreatic endocrinogenesis}. (\textbf{A}) 3D SCD latent space trained on scRNA-seq data for pancreatic endocrinogenesis measured at embryonic day 12.5, 13.5, 14.5, and 15.5 from \cite{bastidas2019comprehensive} colored by cell type (top) and by day (bottom). (\textbf{B}) 3D SCD latent space trained only on data from one cell type (EP, the small purple cluster at the top), preserves the structure across days (top) and cell types (bottom). (\textbf{C}) Quantitative benchmarks of local (K-NN) and global (Spearman) OOD re-embedding consistency for different methods and hyperparameters (10 repetitions each). (\textbf{D}) Coloring the latent space by the decoded gene expression for \textit{Ngn3} (blue), \textit{Nkx6.1} (green) and \textit{Ptf1a} (purple) with latent-space gradients for each shown for day 12.5 and 13.5 EP cells displaying a clear bifurcation and differentiation for the SCD model trained on all data (\textbf{E}) and only EP cells.}
\label{fig:figure4}
\end{figure*}

Because SCD learns not just an embedding, but also models the geometric manifold underlying gene programs, we can analytically define a \textit{gradient} for each program as the latent-space direction that decodes to its maximal increase. Computing these gradients near the latent points for day 2 undifferentiated cells (Fig.~\ref{fig:figure3}D, red box on left, vectors on right), we observe that different gene programs differentially compete to create bifurcations that bias future cell fate. The role of geometric regularity, then, is to accurately capture interpretable gene programs in the measured data (Fig.~\ref{fig:figure3}E right), and to quantitatively extend them between and beyond the measured data points to faithfully map new OOD data (Fig.~\ref{fig:figure3}E left).

\subsection{Cell Fate Prediction in Endocrinogenesis}
\label{subsec:Endocrinogenesis}

To demonstrate SCD's performance in a more extreme setting, we model scRNA-seq data during pancreatic endocrinogenesis \cite{bastidas2019comprehensive} and test OOD prediction not across time (early times still contain mature cell types), but cell fate type. In \cite{bastidas2019comprehensive}, pancreatic epithelial cells were sequenced on days 12.5, 13.5, 14.5, and 15.5, and annotated as 8 main types. We trained a 3D SCD autoencoder on all of the data (full) and observed that SCD well-captured distinct cell types (Fig.~\ref{fig:figure4}A top) and progression across days (bottom). Then we trained a second, independent SCD autoencoder on data only from the endocrine progenitor-precursor (EP) cells at a critical transition in endocrine commitment, and again found that the remaining cells, not included in training, re-embedded to preserve the structure of both cell type and day (Fig.~\ref{fig:figure4}B), with clearly better local and global OOD consistency \textit{versus} all other methods (Fig.~\ref{fig:figure4}C).

\begin{figure*}[!ht]
\begin{center}
\includegraphics[width=\textwidth]{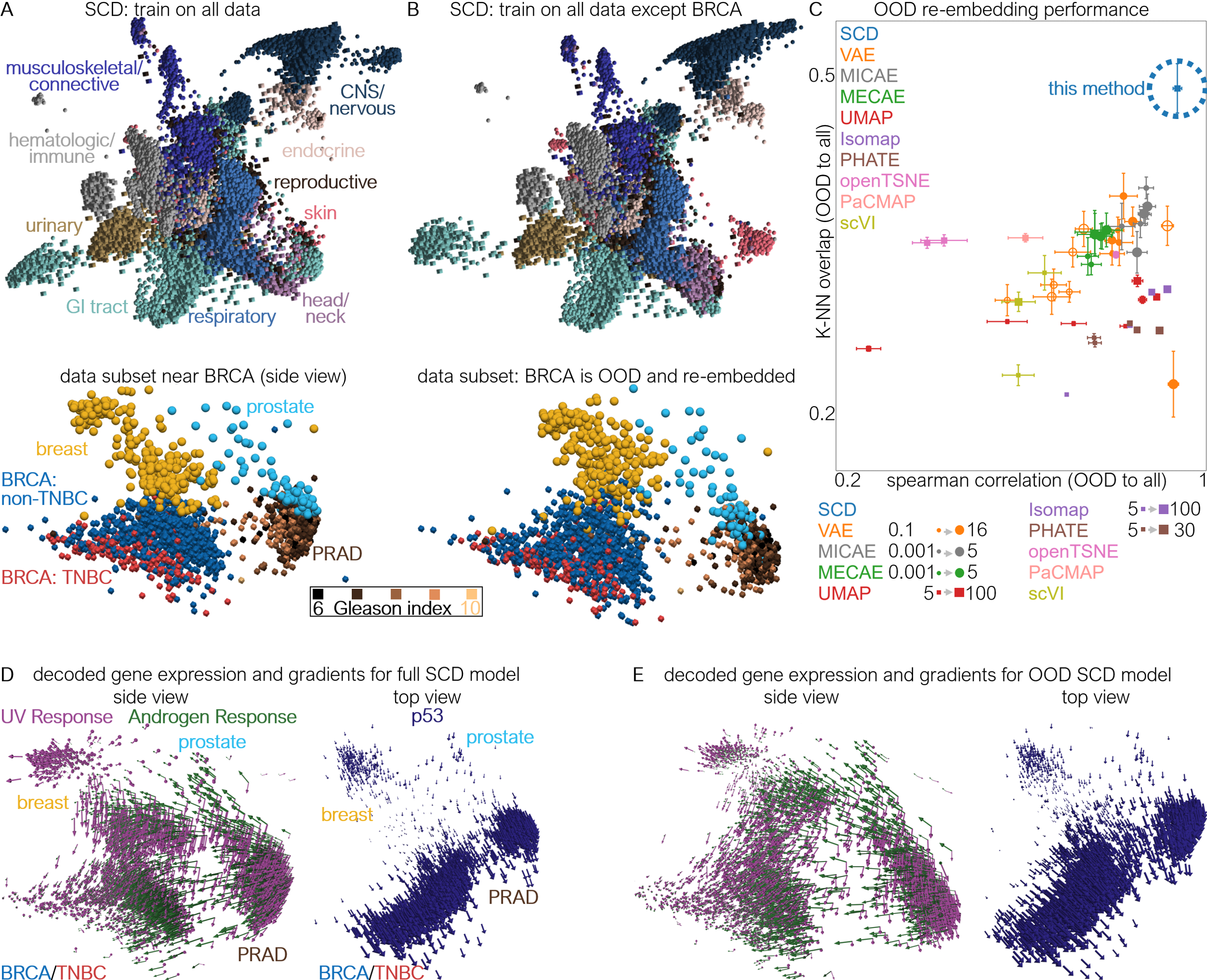}
\end{center}
\caption{\textbf{OOD prediction of breast cancer phenotypes}. (\textbf{A}) 3D SCD latent space trained on bulk RNAseq data from samples of 30 human healthy tissues (n=18,671, testis excluded) and from tumors with 33 cancer types (n=11,348)\cite{weinstein2013cancer,lonsdale2013genotype,wilks2021recount3}, eachcolored by coarse organ type (top), and a subset (bottom) including healthy breast (gold), breast invasive carcinoma (BRCA) separated as triple-negative breast carcinoma (TNBC: red) and non-TNBC (blue), healthy prostate (light blue), and prostate adenocarcinoma (PRAD: colored by Gleason score). Note the parallel progression in the two lower plots from healthy breast and prostrate tissue to increasingly challenging cancerous tissue. (\textbf{B}) 3D SCD latent space trained without any BRCA samples (top), which re-embed nearly identically OOD (bottom). (\textbf{C}) Quantitative benchmarks of local (K-NN) and global (Spearman) OOD re-embedding for different methods and hyperparameters (10 repetitions each). (\textbf{D}) Latent-space gradients of the gene program scores for UV Response (purple), androgen response (green), and p53 (blue) for the full and (\textbf{E}) OOD models.}
\label{fig:figure5}
\end{figure*}

To understand the emergent behaviors geometrically modeled and extrapolated by SCD, we color the points by the decoded expression of three genes that contribute to pancreatic differentiation: Neurog3 (\textit{Ngn3}), \textit{Nkx6.1}, and \textit{Ptf1a} \cite{bastidas2019comprehensive,schaffer2010nkx6} (Fig.~\ref{fig:figure4}D left). Specifically, \textit{Nkx6} and \textit{Ptf1a} are cross-antagonistic and act as a switch for priming endocrine \textit{versus} acinar lineages \cite{schaffer2010nkx6}, while \textit{Ngn3} leads to further commitment as endocrine precursors \cite{bastidas2019comprehensive}. We find that \textit{Ngn3} expression sharply elevates along the endocrine branch (blue), and that \textit{Nkx6.1} (green) and \textit{Ptf1a} (purple) are disjointedly expressed along the vertical axis. Plotting their latent-space gradients for day 12.5 and 13.5 EP cells with low \textit{Ngn3} expression \cite{bastidas2019comprehensive} (Fig.~\ref{fig:figure4}D right, from the red dashed box on left), we find the antagonistic relation between \textit{Nkx6.1} and \textit{Ptf1a} manifests as gradients that are almost exactly antiparallel. We also find that the \textit{Ngn3} gradient is orthogonal to this antiparallel axis, and is negligible until high \textit{Nkx6.1} and low \textit{Ptf1a} expression (blue arrows). The geometric manifestation of the genetic mechanisms of antagonistic priming (anti-parallel gradients) and commitment are captured and extrapolated in the OOD SCD model, thereby producing accurate OOD predictions (Fig.~\ref{fig:figure4}E).

\subsection{Breast Cancer Severity Prediction}
\label{subsec:BreastCancer}

To demonstrate SCD's capabilities beyond single cells and development, we model bulk RNAseq data from over 20,000 samples of $\sim70$ different human healthy tissue and tumor types \cite{weinstein2013cancer,lonsdale2013genotype,wilks2021recount3}, and test OOD prediction of tumor severity in breast invasive carcinoma (BRCA). Previous work by us and others has shown that autoencoder frameworks can reveal biologically relevant structure in these datasets, albeit with relatively large (n=100) latent dimensions\cite{VIBERT20211380,GREENE2018}. Here we trained a 3D SCD autoencoder on all of the data (full) and observed that SCD well-separated different tissue and tumor types (Fig.~\ref{fig:figure5}A top). Focusing on a subset of breast and prostate samples (bottom), we observe a common axis from healthy to tumor samples (front view, vertically down). We also observe a common axis of tumor severity (front view, downwards and left) for BRCA towards the triple negative breast carcinoma subtype (TNBC, \cite{foulkes2010triple}), which is resistant to hormone therapy, and has higher relapse rates, greater metastatic potential, and lower survival rates \cite{garrido2019insights} and for PRAD from low to high Gleason score. 

To test OOD in this context we next trained a second, independent SCD autoencoder after removing all breast cancer (BRCA) cases from the data.  We then re-embedded the BRCA samples and observe that both the global structure (Fig. \ref{fig:figure5}B top) and the local neighborhood of BRCA, PRAD and corresponding healthy breast and prostate tissues (Fig. \ref{fig:figure5}B bottom) are preserved.  Quantification of both the global Spearman correlations and K-NN overlap of nearest neighbor consistency again demonstrates that SCD outperforms all other tested methods (Fig. \ref{fig:figure5}C).  To understand the gene expression patterns geometrically modeled and extrapolated by SCD allowing this robust OOD performance, we investigated gene signatures reflecting immune activation (the MsigDB UV Response signature), hormone receptor activity (Androgen Response signature) and DNA damage (p53 signature).  When training on either the full data (Fig. \ref{fig:figure5}D) or OOD leaving out all BRCA samples from training (Fig. \ref{fig:figure5}E) we see that these three signatures structure the local space around breast cancer, prostate cancer, and healthy breast and prostate tissue.  Specifically, the gradients of the immune/UV Response signature and hormone receptor activity/Androgen Response signatures are largely orthogonal and are highest in the luminal BRCA and low Gleason grade PRAD samples.  The gradient of the DNA damage/p53 response signature is again orthogonal to the previous two signatures, and increases in magnitude according to tumor aggressivity, with lowest values in the healthy tissues and highest values in the TNBC and high Gleason grade PRAD samples.  Learning these patterns of gene expression from the healthy breast, healthy prostate, and PRAD samples presumably allows SCD to extrapolate to the OOD BRCA cases in this context.

\section{Discussion}
In this work, we tackled the problem of building interpretable and predictive nonlinear models of emergent behavior in complex systems from high-dimensional data. Compared to other methods that try to preserve neighbor similarity, linear structure, statistical structure, or partial measures of distortion, we found that taking a complete decomposition of all distortions and selectively regularizing them using SCD produced significantly better local and global OOD predictions. In addition, we found that the resulting models' latent coordinates were interpretable, and quantitatively captured and extended known physical processes at the level of both collective gene programs and causal single gene mechanisms. As a result, SCD accurately recapitulates much of the full structure of complex emergent processes from a small and mechanistically limited subset of data. This accuracy is not only useful for making predictions on new data, but also inspires confidence in the stability of the current model as it is less likely to change dramatically when new measurements from future days and unseen cell types are incorporated. 

A core principle behind SCD is to define a complete decomposition by first making explicit the problem structure. Across potential applications from elasticity \cite{lazar2016irreducible} and quantum states \cite{weinberg1995quantum} to general differential maps \cite{o1966fundamental,besse2007einstein}, each decomposition depends on the specific structure of the problem, which is determined by quantities that remain invariant under specific actions. In the particular decomposition presented in this work for autoencoders, we define our representations by considering the bare minimal structure induced by a differentiable map between vector spaces: the fact that some directions are \textit{privileged} over others depending on how the outputs change with the inputs. (We shall see in the methods that the encoder map $f$ at a point $\bm{x}$ distinguishes the tangent space of its leaf in data space, decomposing the Hessian into 5 encoder representations, and the decoder map $g$ at a latent space point $\bm{z}$ distinguishes the tangent space of the model manifold in data space at $g(\bm{z})$, leading to two decoder representations.) By adding additional structure to the problem (e.g. equipping the spaces with a metric), additional decompositions emerge. Hence, the point of SCD is not to introduce one universal decomposition, but rather to state up front the assumptions being made about the problem structure to produce, interpret, and selectively regularize a complete set of components that fall out from those assumptions. 

In the context of biology, then, the present SCD autoencoder decomposition makes a simple assumption from empirical observations: from neural representations of the world \cite{kim2026hippocampus} to gene expression programs \cite{kim2024gammaFIXED}, important biological processes often manifest along privileged directions in the high-dimensional state-space of neurons and genes, and this present SCD decomposition quantitatively realizes all of the unique ways that distortions can manifest given that observation. The fact that the resulting models consistently produce accurate OOD predictions in different contexts provides evidence that the geometric inductive bias of SCD fundamentally aligns with not just the points in one dataset, but the organizational principles leveraged across biological processes.

Another core principle of SCD is interpretability. A significant portion of the discussion surrounding interpretability in dimensionality reduction involves the specific organization of the embedded points, including clusters, branching, and developmental trajectories \cite{zhu2026revealing,weinreb2020lineage,bergen2020generalizing,moon2019visualizing}. While such approaches have yielded crucial insight into diverse biological processes, this reliance can be sub-optimal for several reasons, such as the difficulty of mapping each latent point back to a feature vector of gene expression \cite{mika1998kernel}, and severe latent-space distortions that make interpreting non-nearest neighbor organization difficult \cite{arvanitidis2017latent}. SCD overcomes this reliance by accounting for all distortions in both the encoding and decoding to build a latent-space that models not just the data points, but the underlying biological processes that organize those points. This model consists of both the low-dimensional pathways in gene-expression space (decoder), and also how new and noisy data off of the manifold project to a specific latent coordinate (encoder). This model allows us to quantitatively interrogate gene programs and drivers directly in the mathematical structure of the latent space, even in new conditions and regions where we don't yet have data, instead of relying on the presence of neighboring data points. 

Another aspect of interpretability that SCD addresses is the interpretability of the regularization. Many modern dimensionality reduction techniques include some form of regularization to learn better representations of the data \cite{kingma2013auto,higgins2016beta,lee2023explicit,mcinnes2018umap,balasubramanian2002isomap,van2008visualizing,wang2021understanding,lopez2018deep,zhu2026revealing}. While these regularizations are interpretable in the sense that it is clear which distortion is being removed, it is much more difficult to interpret which distortions \textit{remain}. This difficulty arises because introducing nonlinearity into the dimensionality reduction process dramatically increases the space of possible models, and suppressing one, or even several types of distortion \textit{subtractively} does not account for all distortions. SCD overcomes this difficulty by enabling \textit{additive} curvature: by accounting for all distortions into invariant and interpretable components, we can start from a flat, distortion-free model (i.e. PCA), and systematically add curvatures that are physically interpretable to better explain the data in a hypothesis-driven way. 

As a final point of discussion, we note that SCD deals with not just one network (i.e. one encoder or one decoder), but also with their composition (i.e. the autoencoder). This ability to handle compositions is increasingly important as deep learning foundation models increase in architectural complexity and in their ability to incorporate different data modalities \cite{athaya2023multimodal,csendes2025benchmarking}. As the complexity of models increases, their ability to generalize and make predictions does not necessarily improve \cite{kedzierska2025zero}. In this context, SCD offers a principled structure and a potential means to incorporate and regularize according to known biology (e.g. by incorporating known gene-transcription factor or gene-chromatin interactions) without needing to assume a specific mathematical form for their relationship \cite{kamimoto2023dissecting}.

\section{Potentials for the future}

We believe this work may have broad implications for our understanding of artificial intelligence, and for the creation of interpretable scientific models in diverse fields. We speculate here about possible ambitious applications.

Can we use our methods to understand, or even improve, the performance of deep neural networks? As an example, we could use our SCD of gene expressions in cancer (section~\ref{subsec:BreastCancer}, ref.~\cite{kim2024gammaFIXED}) with the original variational autoencoder (VAE) treatment of Vibert et al.~\cite{VIBERT20211380} with 100 latent space dimensions. We could use SCD to find a three-dimensional manifold fitting the Vibert's latent space coordinates, and compare the results to a direct SCD of the data. Do the latent space coordinates match? Are the resulting OOD predictions better (gaining valuable information from the VAE fit)? If the three-dimensional representations are similar, we (a)~discover that the large-dimensional latent space allows the VAE to avoid the problems illustrated in Fig.~\ref{fig:figure1}, and (b)~glean a first approximation to the way the VAE understands the data (providing an explanation of the otherwise oracular VAE predictions). If the SCD applied to the VAE differs substantially from the direct SCD, we could explore pre-training a network using SCD with a small latent space, then use that as initial settings for an autoencoder with the large latent space, and see if getting the SCD `big picture' right can improve the performance of more sophisticated analysis. 

Can we use SCD to develop scientific models directly from big data? (a)~SCD generates a low-dimensional representation for the high-dimensional behavior of a high-dimensional space of physical systems that can be remarkably faithful to the data. 
Recently, SCD has modeled how mice learn to navigate mazes to glean rewards (hippocampal cognitive maps~\cite{kim2026hippocampus}), 
turning seemingly random firing of thousands of neurons over a week of experiments into interpretable three-dimensional manifolds depending on signaling events, space, and time. (b)~Historically, experience and wisdom have guided the development of new materials with optimal properties. Exciting advances in AI promise to generate similar predictions, but without a guide of what important features guide the behavior. Recently, SCD has also found~\cite{kim2026charting} that just a few combinations of microscopic descriptors capture the vast majority of variance in material properties, autonomously segregating (e.g.) superconductors from ordinary materials, predicting their transition temperatures, and furthermore distinguishing superconducting families in ways that transcend chemical similarity alone. 

In modern science, an ideal model can predict the complete behavior in space, time, and external conditions of complex systems. Except in special circumstances (small parameters, separation of scales in length or time, proximity to critical points or bifurcations) we do not generally expect the predictions of the model to be governed by microscopically derivable equations (although sometimes this can be done~\cite{transtrum2014model,QuinnATMS22}). We are happy to begin with simple models that capture the most important variations, and gradually develop more sophisticated, detailed models as our knowledge develops and our applications become more demanding. We believe that SCD is a step in this direction.

\newpage

\section{Methods}

In this section, we provide motivation, derivation, and explicit formulas for measuring and controlling the different curvatures and other costs used in our Structural Curvature Decomposition. There will be a large number of physically different curvatures, and each may be important to control in different applications -- either because they represent physics that needs to be expressed, or artifacts that need extra suppression. In our applications so far, we have found success by strongly suppressing all encoder curvatures and the decoder parameter effects curvature, while adjusting the decoder extrinsic curvature to allow moderate-angle deviations from flatness in the range of the behavior. This success is heralded by the information geometry result~\cite{QuinnATMS22} that complex nonlinear multiparameter models have model manifolds that are remarkably thin and flat. It can also be understood by noting how many independent second derivatives there are for a low-dimensional manifold in a large-dimensional data space. Allowing substantial distortions of the parameterizations or encoder curvatures has so far not been needed for getting scientific insight from high-dimensional data. We shall discuss approaches to collect several of these curvatures together into one calculation, for applications like ours that do not need separate controls.

Our autoencoder is a mathematical structure composed of 
\begin{itemize}
\item Two Euclidean vector spaces (the $N$ dimensional {\em data space} $\mc{V}$ of vectors $\bm{x}$, and the $k$ dimensional {\em latent space} $\mc{W}$ of vectors $\bm{z}$). We choose $N$ large and $k$ small.
\item A symmetry group under rotations for each vector space, 
\item An encoding submersion map $f$ from data space to the latent space
\item A decoding immersion map $g$ from the latent space into a submanifold of the data space, 
\item Data points $\bm{d}$  in $\mc{V}$ to be fit by the autoencoder,
and
\item A cost function $Cost$ that enforces low curvatures in $f$ and $g$, good fits of the data $\bm{d}\approx g(f(\bm{d}))$, and coherence of the encoder and decoder $g(\bm{z})\approx g(f(g(\bm{z})))$ (so that a point $\bm{x}$ on the model manifold $\bm{x} = g(\bm{z})$ maps to itself when fed into the autoencoder $g\circ f$).
\end{itemize}
In subsection~\ref{subsec:Curvatures} we generate a family of curvatures for the encoder and decoder. Here we break our rotational symmetries to identify invariant subspaces of the vector spaces that respect the current encoder leaves and decoder tangent spaces, which allow us to decompose our Hessians into pieces whose squared curvatures can be independently penalized in the cost.%
\footnote{Note that we do not generate irreducible representations of the symmetry groups of the Hessians, as is traditional for example in elastic theory~\cite{lazar2016irreducible}. Our decompositions of the Hessians are motivated by the rotational symmetries of the two {\em vector spaces} that remain unbroken by the local tangent space of the model manifold for the decoder, and by the leaves of the encoder in data space.
We find this decomposition both physically motivated and adequate for this application.}
In part~\ref{subsubsec:EncoderSubmersion}, we use the kernel and gradient of $f(\bm{x})$ to decompose $\mc{V}$ into directions tangent to the leaves and directions spanned by the gradients of $f$. We use these invariant spaces to decompose the Hessian of the encoder at a point $\bm{x}$ into pieces describing curvature tangent to the leaves, transverse to the leaves, and curvatures along directions mixing the two. We then further decompose these curvatures into those symmetric and antisymmetric in the directions transverse to the leaves. In part~\ref{subsubsec:DecoderImmersion}, we use the function $g$ to decompose the target space $\mc{V}$ at a point $g(\bm{z})$ into a piece tangent and a piece normal to the model manifold that is being fit to the data. This decomposes our decoder Hessian into pieces that calculate the extrinsic and parameter-effects curvatures, familiar from differential geometry. 

In subsection~\ref{subsec:CurvatureCalc} we explicitly calculate scalars characterizing the total curvatures of each of these pieces of our Hessian, the costs associated with the couplings $f\circ g$ and $g\circ f$ describing the fit to data and the coherence under decoding the encoded manifold, and an alignment cost that enforces the leaves to remain roughly perpendicular to the model manifold. We discuss how the equally-weighted sum of these cost terms collapses them into the norms of the encoder and decoder cost Hessians -- they allow complete control over all curvatures. 

In subsection~\ref{subsec:Costs} we summarize the resulting cost function, discuss our experience and recommendation in setting the hyperparameters and sampling regions, and how the best approach may differ in significantly new applications.

\subsection{The curvatures: Representations, invariants, and geometry}
\label{subsec:Curvatures}
We pursue a complete decomposition of all second-order distortions, both for the differentiable encoder map $f: \mc{V} \rightarrow \mc{W}$ from the data space $\mc{V}$ with coordinates $(x_1,\dotsm,x_N)$ to the latent space $\mc{W}$ with coordinates $(z_1,\dotsm,z_k)$, and also for the decoder map $g: \mc{W} \rightarrow \mc{V}$. 
We decompose them into pieces defined by subspaces of $\mc{V}$ and $\mc{W}$ invariant under their rotational symmetries. Considering the encoder, a point $\bm{p} \in \mc{V}$, these distortions manifest as a Hessian tensor $\mc{H}$ of $f$ where the first two source slots are symmetric by the equality of mixed partial derivatives and the third slot lives in $\mc{W}$. While the derivatives involved in constructing this tensor naturally produce co-vectors in the source slots, we will first decompose our Hessian by treating derivatives and $\mc{H}$ purely as tensors such that $\mc{H} \in \mathrm{Sym}^2(\mc{V}) \otimes \mc{W}$, and later realize these components in a coordinate-invariant way. The decoder $g: \mc{W} \rightarrow \mc{V}$ will be decomposed similarly.

\subsubsection{Encoder as a submersion}
\label{subsubsec:EncoderSubmersion}
Consider the encoder \textit{submersion} $f:\mc{V}\to\mc{W}$ with
$\mathrm{dim}~\mc{V} > \mathrm{dim}~\mc{W}$. The inverse image of a point $\mathbf{z}$ in $\mc{W}$ is a leaf in $\mc{V}$ (Fig.~\ref{fig:figure2}A). The differential of the map $D f_{\bm{p}}: T_{\bm{p}} \mc{V} \rightarrow T_{f(\bm{p})} \mc{W}$ canonically defines the $N-k$ dimensional subspace tangent to the leaves, $\mc{T} := \mathrm{ker} Df_{\bm{p}}$, which is the first of two subspaces that split $\mc{V}$. We define the second subspace by choosing a $k$-dimensional complement $\mc{N} := \mathrm{span}\{\nabla f^1,\dotsm,\nabla f^k\}$, where $\nabla f^a$ is the gradient of $f^a$ with respect to the source coordinates that we treat as a vector in $\mc{V}$, thereby splitting our original space $\mc{V} = \mc{T} \oplus \mc{N}$. This second subspace corresponds to directions that are transverse to the leaves. Further, because the geometry of how $f$ changes in the target $\mc{W}$ is manifest in the source $\mc{V}$ through changes across leaves captured by $\mc{N}$, we choose to explicitly identify $\mc{N}$ with $\mc{W}$. These subspaces define a subgroup of the rotational symmetry group $SO(\mc{V})$ that respects this split as $G := SO(\mc{T}) \times SO(\mc{N})$.

This split then is a natural way to decompose our tensor. Specifically, we can project our tensor onto $\mc{T}$ and $\mc{N}$ along each of the two source slots, which produces three non-overlapping and spanning sub-tensors: 
\begin{align*}
    \mc{H}^{\mc{T}\mc{T}} &= \mathrm{Sym}^2(\mc{T}) \otimes \mc{W}\\
    \mc{H}^{\mc{N}\mc{N}} &= \mathrm{Sym}^2(\mc{N}) \otimes \mc{W}\\
    \mc{H}^{\mc{T}\mc{N}} &= \mc{T} \otimes \mc{N} \otimes \mc{W}
\end{align*} 
(with $\mc{H}^{\mc{N}\mc{T}}$, which is equivalent to $\mc{H}^{\mc{T}\mc{N}}$.)
Each of these three tensors is invariant under the group action, and we decompose them further into subrepresentations of the symmetry group. 
An element of $\mc{H}^{\mc{T}\mc{T}}$ stays within $\mc{H}^{\mc{T}\mc{T}}$ under G (invariant) and is symmetric in the source indices. An element of $\mc{H}^{\mc{N}\mc{N}}$ remains in $\mc{H}^{\mc{N}\mc{N}}$ under G (invariant), and because we chose to identify $\mc{N}$ with $\mc{W}$, $\mc{H}^{\mc{N}\mc{N}}$ further decomposes into a symmetric $\mc{H}^{\mc{N}\mc{N}+}$ and antisymmetric $\mc{H}^{\mc{N}\mc{N}-}$ components by permuting either of the first two source slots with the third target slot.%
\footnote{\label{foot:WeirdDecomposition}
The standard group-representation decomposition one would use in the space of Hessians would decompose this three-index tensor into a totally symmetric piece $\mathcal{S}$ and a piece with the residual symmetry $\mathcal{R}$. Our decomposition, based on the broken rotational symmetries of the {\em vector spaces}, is more natural here (see footnote~\ref{foot:WeirdDecomposition2})}.
Similarly, $\mc{H}^{\mc{T}\mc{N}}$, has a further decomposition into a symmetric $\mc{H}^{\mc{T}\mc{N}+}$ and antisymmetric $\mc{H}^{\mc{T}\mc{N}-}$ component from permuting the second $\mc{N}$ slot with the third $\mc{W}$ slot. In total, our encoder Hessian decomposes into five representations: $\mc{H}^{\mc{T}\mc{T}}$, $\mc{H}^{\mc{N}\mc{N}+}$, $\mc{H}^{\mc{N}\mc{N}-}$, $\mc{H}^{\mc{T}\mc{N}+}$, and $\mc{H}^{\mc{T}\mc{N}-}$.

\subsubsection{Decoder as an immersion}
\label{subsubsec:DecoderImmersion}
Next, consider the \textit{immersion} $g$  with $\mathrm{dim}~\mc{W} < \mathrm{dim}~\mc{V}$. This mapping defines the latent-space coordinates on the model manifold that we are fitting to the data. We are interested here not only in the intrinsic Riemannian curvature but the more general {\em extrinsic} curvature, to penalize unnecessary bending of the manifold in data space, and also the {\em parameter effects} curvature that penalizes distortions between distances in latent space and those on the manifold.

The differential of the immersion map $Dg_{\bm{p}}: T_{\bm{p}} \mc{W} \rightarrow T_{g(\bm{p})}\mc{V}$ defines a canonical subspace in the \textit{target} defined by $\mc{T} = \mathrm{image}(D g_{\bm{p}})$, giving the directions tangent to our model manifold. We define the complement subspace as $\mc{N} = \mathrm{ker}((Dg_{\bm{p}})^{\top})$ that corresponds to directions normal to the manifold, splitting now the target space as $\mc{V} = \mc{T} \oplus \mc{N}$. In contrast to the submersion, the geometry of $g$ is manifest in the target $\mc{V}$, \textit{not} in the source $\mc{W}$, and identifying how changes in $g$ along $\mc{N}$ in the target relates to $\mc{W}$ in the source requires additional structure that we will add explicitly later. Hence, unlike in the submersion, we choose not to explicitly identify $\mc{N}$ with $\mc{W}$. The resulting split defines a subgroup of the rotational symmetry group $SO(\mc{V})$ that respects this split as $G := SO(\mc{T}) \times SO(\mc{N})$. This split is a natural way to decompose our Hessian tensor of the immersion, $\tilde{\mc{H}}$, not along the two source slots as in the submersion, but rather along the one target slot, producing two sub-tensors:
\begin{align*}
\tilde{\mc{H}}^{\mc{T}} &= \mathrm{Sym}^2(\mc{W}) \otimes \mc{T}\\
\tilde{\mc{H}}^{\mc{N}} &= \mathrm{Sym}^2(\mc{W}) \otimes \mc{N}.
\end{align*}
These sub-tensors are invariant under $G$. Unlike in the submersion, we do not explicitly identify the source slots $\mc{W}$ with the target slot $\mc{T}$, so that these two slots live in different spaces, and thus we choose not to allow permutations that would split them further. This procedure produces two representations: $\tilde{\mc{H}}^{\mc{T}}$ and $\tilde{\mc{H}}^{\mc{N}}$, which will be used to constrain the parameter-effects and extrinsic curvatures, respectively.

\subsection{Coordinate-invariant calculation of curvatures}
\label{subsec:CurvatureCalc}
Now that we have defined our curvatures, we next seek to compute their norms as scalars in a manner that is coordinate invariant. In the specific case of an autoencoder with a low-dimensional bottleneck, the encoder acts as a submersion that maps from a high- to a low-dimensional vector space, and the decoder acts as an immersion that maps from a low- to a high-dimensional vector space. Hence, SCD for autoencoders requires computing the norms of 5 encoder submersion representations, 2 decoder immersion representations, and the agreement between the encoder and decoder.

\subsubsection{Encoder curvature norms}
\label{subsubsec:EncoderCurvatures}
We conceptualize the encoder as a submersion mapping from a source Euclidean data space to a target Euclidean latent space
\begin{align}
    \label{eq:encoder}
    f: \mc{V} = \mathbb{R}^N \rightarrow \mc{W},
\end{align}
where $N > k = \mathrm{dim}~\mc{W}$. To split the source space, we take the Jacobian
\begin{align}
    \label{eq:encoder_jacobian}
    J_{i}^{\alpha} = \partial_i f^{\alpha} = \frac{\partial f^{\alpha}}{\partial x^{i}},
\end{align}
whose kernel defines $\mc{T}$, and whose rows, if treated as vectors, span $\mc{N}$ to yield $\mathbb{R}^N = \mc{T} \oplus \mc{N}$. In Eq.~\ref{eq:encoder_jacobian}, and for subsequent sections, we preserve coordinate-invariance by respecting the vector/co-vector relationship through the raised and lowered indices.

There are two metrics for the latent space $\mc{W}$: the Euclidean metric $\delta^{\alpha\beta}$ and a pushforward metric induced by the  Jacobian~\cite{tu2011manifolds}
\begin{align}
    \label{eq:encoder_metric}
    G^{\alpha \beta} = J_{i}^{\alpha} \delta^{ii'} J_{i'}^{\beta} = \partial_i f^{\alpha} \delta^{ii'} \partial_{i'} f^{\beta},
\end{align}
where $\delta^{ii'} = \delta_{ii'}$ represents the Euclidean metric in the data space, and the pushforward obeys
\begin{align}
    G_{\alpha \beta}G^{\beta \gamma} = \delta_{\alpha}^{\gamma}
\end{align}
The Hessian tensor is given by two partial derivatives
\begin{align}
    H_{ij}^{\alpha} = \partial_i \partial_j f^{\alpha} = \frac{\partial^2 f^{\alpha}}{\partial x^i \partial x^j}.
\end{align}
The total curvature cost of the encoder, if we weigh all subcomponents of $H$ equally, is 
\begin{equation}
\label{eq:TotalEncoderCost}
\lambda_\mathrm{E} ||H||^2 = \lambda_\mathrm{E} H^\alpha_{ij} H^\beta_{ij} G_{\alpha \beta}.
\end{equation}
We shall define five cost contributions which sum to $||H||^2$, by defining projections onto the leaf normals and the leaf tangents.

We define an intermediate projection of the Hessian onto the leaf normals $\mc{N}$ as
\begin{align}
\label{eq:Mdefined}
M_{i}^{\alpha \beta} = H_{ij}^{\alpha} \delta^{jj'} J_{j'}^{\beta},
\end{align}
and the symmetric and antisymmetric components between the source slot projected onto $\mc{N}$ ($\beta$) and the target slot ($\alpha$) corresponds to
\begin{align} \label{eq:encoder_pm} \Mplusminus^{\alpha\beta}_{i} = M_{i}^{\alpha \beta} \pm M_{i}^{\beta \alpha}.
\end{align}
For notational convenience, we also define the orthogonal projector onto the leaf normals as
\begin{align}
    P_{ij} = J_{i}^{\gamma} G_{\gamma \epsilon} J_{j}^{\epsilon},
\end{align}
and onto the leaf tangents as
\begin{align}
    Q_{ij} = \delta_{ij} - P_{ij}.
\end{align}
The costs of all 5 submersion curvatures can be computed using coordinate-invariant contractions of the above quantities (where contractions between two lower indices implicitly use $\delta^{ii'}$ as an intermediate to raise one index), and are given by (see Fig.~\ref{fig:figure2}B)
~\\

\noindent Leaf Bending:
\begin{align}
\label{eq:norm_TT}
\lambda_\mathrm{TT}  ||\mc{H}^{\mc{T}\mc{T}}||^2 = \lambda_\mathrm{TT} H_{ij}^{\alpha} H_{kl}^{\beta}G_{\alpha\beta} Q_{ik} Q_{jl}.
\end{align}

\noindent Metric Deformation (stretch/shear) Transverse to Leaf%
\footnote{\label{foot:WeirdDecomposition2} 
We believe our method controls physically meaningful features of the geometry of the encoder (as described by the names of the different terms in the cost). But for those interested in the relation to more traditional group theory, here are the details. 
One can check that the norm of the complete transverse $\mc{NN}$ block  $||H^\mc{NN}||^2 = ||K||^2$, where $K^{\alpha\beta\gamma} = H_{ij}^\alpha J_i^\beta J_j^\gamma$. (Expand $P_{ij}$ and note that $||K||^2$ has three $G$ lowering operators.) We write the traditional representation decomposition of
$K^{\alpha\beta\gamma}= S^{\alpha\beta\gamma}+R^{\alpha\beta\gamma}$ where $S$ is the piece totally symmetric under permutations and $R$ has a more complex symmetry (footnote~\ref{foot:WeirdDecomposition}). One can show also that $||H^{\mc{NN}\pm}||^2 = ||K\pm K'||$, where $K'^{\alpha\beta\gamma} = K^{\gamma\beta\alpha}$. This works out to 
give the transverse metric deformation $||H^{\mc{NN}+}||^2 = 4||S||^2 + ||R||^2$, and the leaf-spin curvature term $||H^{\mc{NN}-}||^2 = 3||R||^2$. (This makes the sum equal to $4||H^{\mc{NN}}||^2 = 4(\left||S||^2 + ||R||^2\right)$, as it should.) The standard $S/R$ decomposition seems not to have a useful geometrical interpretation here; we want to independently tune transverse metric deformation and leaf-spin curvature. But it does illustrate that forbidding transverse metric deformation will also necessarily suppress leaf-spin curvature.}
\begin{align}
\label{eq:norm_NN+}    (\lambda_\mathrm{NN+}/4) & ||\mc{H}^{\mc{N}\mc{N}+}||^2 \\
& = (\lambda_\mathrm{NN+}/4) \Mplus_{i}^{\mu\nu} \Mplus_{k}^{\rho \sigma} G_{\mu \rho} G_{\nu \sigma} P_{ik}.\nonumber
\end{align}

\noindent Metric Deformation (stretch/shear) Tangent to Leaf
\begin{align}
\label{eq:norm_TN+}    (\lambda_\mathrm{TN+}/2)& ||\mc{H}^{\mc{T}\mc{N}+}||^2 & \\ & = (\lambda_\mathrm{TN+}/2) \Mplus_{i}^{\mu\nu} \Mplus_{k}^{\rho\sigma} G_{\mu\rho} G_{\nu\sigma} Q_{ik}.\nonumber
\end{align}

\noindent Leaf Spin Curvature
\begin{align}
\label{eq:norm_NN-}
(\lambda_\mathrm{NN-}/4) & ||\mc{H}^{\mc{N}\mc{N}-}||^2 \\ 
& = (\lambda_\mathrm{NN-}/4)  \Mminus_{i}^{\mu\nu} \Mminus_{k}^{\rho\sigma} G_{\mu\rho} G_{\nu\sigma} P_{ik}. \nonumber
\end{align}

\noindent Integrability Obstruction (Leaf drift curvature) 
\begin{align}
\label{eq:norm_TN-}
(\lambda_\mathrm{TN-}/2) &||\mc{H}^{\mc{T}\mc{N}-}||^2 \\ & = (\lambda_\mathrm{TN-}/2)  \Mminus_{i}^{\mu\nu} \Mminus_{k}^{\rho\sigma} G_{\mu\rho} G_{\nu\sigma} Q_{ik}. \nonumber
\end{align}
The normalizations are chosen here so that setting $\lambda_\mathrm{TT} = \lambda_\mathrm{NN+} =\lambda_\mathrm{TN+} =\lambda_\mathrm{NN-} =\lambda_\mathrm{TN-} =\lambda_\mathrm{E}$ makes the total cost $\lambda_\mathrm{E} ||H||^2$ (Eq.~\ref{eq:TotalEncoderCost}). ($M = \tfrac12(\Mplus + \Mminus)$, and the cross terms in $\Mplusminus \Mplusminus$ cancel, so the $\mc{NN}$ terms, quadratic in $\pm M$ are divided by four. But there are two blocks $\mathcal{TN}$ and $\mathcal{NT}$ in $||H||^2$, so the $TN$ terms do double duty, and are divided by two.)


The names of each of these terms follow from their mathematical structure. Since $G^{\alpha\beta} = J_i^\alpha J_i^\beta$, $\Mplus_k^{\alpha\beta} = \partial_k G^{\alpha\beta}$, so $\Mplus$ is the gradient of the pushforward metric (the leaf spacing), and hence is a ``metric deformation'' which can be projected tangent and transverse to the leaves. Similarly, $\Mminus_k^{\alpha\beta} = \partial_k J_i^\alpha J_i^\beta - \partial_k J_i^\beta J_i^\alpha$ is the rate at which the gradients $\nabla f^\alpha$ rotate into one another, justifying ``spin''. Finally, $\Mminus_i^{\alpha\beta} = -[\nabla f^\alpha,\nabla f^\beta]_i$ is the Lie bracket of the gradient fields; its projection onto the leaf tangents is the Frobenius obstruction to integrating the leaf normals into surfaces, justifying ``integrability obstruction''.

\subsubsection{Decoder curvature norms}
\label{subsubsec:DecoderCurvatures}
We conceptualize the decoder as an immersion mapping from the source Euclidean latent space to the target Euclidean data space
\begin{align}
    \label{eq:decoder}
    g: \mc{W} \rightarrow \mc{V}.
\end{align}
To split the target space, we take the Jacobian
\begin{align}
    \label{eq:decoder_jacobian}
    \tilde{J}_{\alpha}^{i} = \partial_{\alpha} g^i = \frac{\partial g^i}{\partial z^\alpha},
\end{align}
where $\mc{T}$ is defined as the image of the Jacobian, and, if treated as vectors, $\mc{N} = \mathrm{ker}((Dg_{\bm{p}})^{\top})$. This Jacobian induces a pullback metric on the source:
\begin{align}
    \tilde{G}_{\alpha\beta} = \tilde{J}^i_{\alpha} \tilde{J}^i_{\beta} = \partial_\alpha g^i \partial_{\beta}g^i.
\end{align}
The Hessian tensor is given by two partial derivatives
\begin{align}
    \tilde{H}^i_{\alpha\beta} = \partial_{\alpha} \partial_{\beta} g^i = \frac{\partial^2 g^i}{\partial z^\alpha \partial z^\beta}.
\end{align}
The total curvature cost of the decoder, if we do not discriminate between bad parameterization and necessary manifold curvature, would be 
\begin{equation}
\label{eq:TotalDecoderCost}
\lambda_\mathrm{D} ||\tilde{H}||^2 = \lambda_\mathrm{D} \tilde{H}^i_{\alpha\beta}\tilde{H}^i_{\gamma\delta}\tilde{G}^{\alpha\gamma} \tilde{G}^{\beta \delta}.
\end{equation}

The costs of the two immersion curvatures can be computed using coordinate-invariant contractions. Let $\Pi^{ij} = \tilde{J}^i_\epsilon \tilde{G}^{\epsilon\zeta} \tilde{J}^j_\zeta$ be the orthogonal projector onto the tangent space $\mc{T}$ of the model manifold. Then we decompose the total decoder cost into

\noindent Parameter Effects Curvature Cost:
\begin{align}
\label{eq:parameter_effects}
  \lambda_\mathrm{PE}    \tilde{H}^i_{\alpha\beta} \tilde{H}^j_{\gamma\delta} \tilde{G}^{\alpha\gamma} \tilde{G}^{\beta\delta} \Pi^{ij}
\end{align}

\noindent Extrinsic Curvature Cost:
\begin{align}  \label{eq:extrinsic}
\lambda_\mathrm{Ext}    \tilde{H}^i_{\alpha\beta} \tilde{H}^j_{\gamma\delta} \tilde{G}^{\alpha\gamma} \tilde{G}^{\beta\delta} (\delta^{ij} - \Pi^{ij}) 
\end{align}
Intuitively, the parameter-effects curvature measures distortions in how the latent-space parametrizes the manifold in $\mathbb{R}^N$, and the extrinsic curvature measures manifold bending into new directions. 
With $\lambda_\mathrm{PE} = \lambda_\mathrm{Ext} = \lambda_\mathrm{D}$, these manifestly sum to the total decoder cost of Eq.~\ref{eq:TotalDecoderCost}.

\subsubsection{Encoder-Decoder agreement}
Compared to the study of submersions or immersions separately, autoencoders invoke their combination, such that we must consider the agreement between them. We recall that for both the submersion and immersion, the geometric content of the maps were manifest in the larger vector space: the source for the submersion, and the target for the immersion. The geometric content of the submersion was contained in the leaves defined by $f$, and the geometric content of the immersion was the submanifold defined by $g$. 

The first point of agreement then is at the intersection of the leaves and the submanifold in the larger space. Specifically, at the point $\bm{x}$ at the intersection of a leaf and the submanifold, we penalize disagreement between that point and the point reconstructed after pushing through the encoder and decoder as
\begin{align}
    \label{eq:coherence}
    \lambda_\mathrm{Coh}&
    ||\bm{x} - g(f(\bm{x}))||^2\\
    =&
    \lambda_\mathrm{Coh}
    ||g(\bm{z})- g(f(g(\bm{z})))||^2 
\end{align}
(so that a point $\bm{x}$ on the model manifold $\bm{x} = g(\bm{z})$ maps to itself when fed into the autoencoder $g\circ f$, as mentioned before).

The second point of agreement is motivated by two complementary points of tension in the encoder and decoder. First is the fact that we could have competing latent-space metrics. The submersion defines a pushforward metric \textit{via} the Jacobian of the encoder $f$, and the immersion defines a pullback metric \textit{via} the Jacobian of the decoder $g$. Hence, we seek a coordinate-invariant contraction of the disagreement between the metrics. But ameliorating this disagreement is insufficient, because the submersion pushforward metric (spacing between leaves) is just one aspect of the geometric content. The other is the orientation of the leaves relative to the submanifold. We desire not only that the leaf spacing mirror the submanifold spacing, but that the leaves are additionally orthogonal to the submanifold~\cite{LEE2020108973}, such that the leaf tangents and submanifold normals overlap and align the encoder and decoder subspace splits on the submanifold.
(See also Otto et al.~\cite{otto2023learning} for an alternative approach for picking fibers that faithfully map the dynamical flow in data space onto the model manifold.)
This alignment is given by the metric-corrected norm of the encoder and decoder Jacobians through the intermediate
\begin{align}
    \tilde{D}_{i}^{\alpha} = J_{i}^{\alpha} - \tilde{J}^{i}_{\beta}\tilde{G}^{\beta\alpha}.
\end{align}
to yield a cost
\begin{align}
    \label{eq:alignment}
    \lambda_\mathrm{AL} \tilde{D}_{i}^{\alpha} \tilde{D}_{i}^{\gamma} \tilde{G}_{\alpha \gamma}.
\end{align}

\subsection{Costs}
\label{subsec:Costs}
The total cost%
\footnote{We also center the data (so that it doesn't drift away from zero) and penalize the decoder metric at the latent-space origin (to avoid strongly distorted affine transformations).}to be minimized is the traditional least-squares sum of the differences between data and their reconstructions
\begin{equation}
C_\mathrm{data} = \lambda_\mathrm{data} \sum_{\bm{d}} |\bm{d}-g(f(\bm{d}))|^2,
\end{equation}
a suitable integral of the encoder cost density $\mathrm{C\mc{V}}$
(Eqs.~\ref{eq:norm_TT}~\ref{eq:norm_NN+},~\ref{eq:norm_TN+},~\ref{eq:norm_NN-},~\ref{eq:norm_TN-})
\begin{equation}
  \begin{aligned}
    \label{eq:CV}
\mathrm{C\mc{V}} =& ~~\lambda_\mathrm{TT} ||\mc{H}^{\mc{T}\mc{T}}||^2 \\
  &+ (\lambda_\mathrm{NN+}/4) ||\mc{H}^{\mc{N}\mc{N}+}||^2 \\
  &+ (\lambda_\mathrm{TN+}/2) ||\mc{H}^{\mc{T}\mc{N}+}||^2 \\
  &+ (\lambda_\mathrm{NN-}/4) ||\mc{H}^{\mc{N}\mc{N}-}||^2 \\
  &+ (\lambda_\mathrm{TN-})/2 ||\mc{H}^{\mc{T}\mc{N}-}||^2
\end{aligned}
\end{equation}
over the region of data space $\mc{V}$,
and the integral of the decoder curvature density and the encoder-decoder agreement $\mathrm{C\mc{W}}$
(Eqs.~\ref{eq:parameter_effects},~\ref{eq:extrinsic},~\ref{eq:coherence}, and \ref{eq:alignment}) over a suitable region of latent space $\mc{W}$,
\begin{equation}
  \begin{aligned}
    \label{eq:CW}
\mathrm{C\mc{W}} =&
  ~\lambda_\mathrm{PE} \tilde{H}^i_{\alpha\beta} \tilde{H}^j_{\gamma\delta} \tilde{G}^{\alpha\gamma} \tilde{G}^{\beta\delta} \Pi^{ij} \\
  &+ \lambda_\mathrm{Ext} (\tilde{H}^i_{\alpha\beta} \tilde{H}^j_{\gamma\delta} \tilde{G}^{\alpha\gamma} \tilde{G}^{\beta\delta} (\delta^{ij}-\Pi^{ij)}) \\
  &+ \lambda_\mathrm{Coh} ||g(\bm{z}) - g(f(g(\bm{z})))||^2, \\
  &+ \lambda_\mathrm{AL} \tilde{D}_{i}^{\alpha} \tilde{D}_{i}^{\gamma} \tilde{G}_{\alpha \gamma}.
  \end{aligned}
\end{equation}

\subsection{Data, Materials, Software Availability}

The Structural Curvature Decomposition autoencoder software (SCDAE) is available in a GitHub repository~\cite{JasonKim_scdae2026}. A companion GitHub site~\cite{JasonKim_scdae_paper2026}, provides the data, the compared methods, the benchmark runners and the paper's statistics. Since many choices depend on details of the problem and the data (parameters have different scales; costs depend on the number of data points, the sampled points in data space in $C\mc{V}$, the region in latent space integrated over in $C\mc{W}$; choices for weighting the costs depend on features of the specific mathematical problem. Rather than providing explicit values for the parameters, integration regions, sampling densities, and sampling strategies, we provide in the second site~\cite{JasonKim_scdae_paper2026} the code and data to reproduce, from scratch, the out-of-distribution (OOD) re-embedding benchmarks (Figs. 3C, 4C, 5C) of the paper below. That means training SCD and every compared method on all three datasets.

For speed, we subsample our training data on a 10K subsample for the ``full'' model with all the data, and train the OOD model on the portion of the sample that doesn't contain the test/OOD points. In section 
\ref{subsec:Hematopoiesis} we calculate the Spearment correlation over a 1M subset of the pairwise distances in the full and OOD-predicted embedding.

We must, however, briefly outline the general strategy we recommend for new problems. With so many knobs, how do we decide how to selectively regularize the different curvatures and other costs? As mentioned earlier, setting all of the new costs to be large compared to $\lambda_\mathrm{data}$ except $\lambda_\mathrm{Ext}$, and tuning the latter until the extrinsic curvatures of the manifold bend only gently across the region of interest, gives good behavior: extrinsic curvature was important to allow. Even there, we we recommend starting with all of the curvatures tuned large (leading effectively to a local principal component analysis), and then tuning down $\lambda_\mathrm{Ext}$ until the behavior becomes comprehensible. Often simply allowing extrinsic curvatures in the decoder may suffice. It may be efficient in that case to calculate the total encoder curvature cost $\lambda_\mathrm{E} ||H||^2$ (Eq.~\ref{eq:TotalEncoderCost}) directly during training, and occasionally monitoring the individual cost components as the training progresses, to see if some encoder curvatures need more regulation (or more flexibility) than others. An alternative approach, when some curvatures seem more problematic, would be to view the different costs as Lagrange multipliers limiting each curvature, and modify them to meet your goals (see~\cite{AlemiTherML} for a thermodynamical approach to machine learning in this spirit). In other applications (such as studying natural foliations with SCD).%
  \footnote{As an example, studying a smectic liquid crystal (with a foliation of equally spaced molecular layers, with a second foliation of layer normals forced to be straight lines to keep them equally spaced), one would usean encoder with leaves corresponding to the generators with a large leaf-bending suppression $\lambda_\mathrm{TT}$, and smectic layers transverse to the generators forced to be single-valued by a strong $\lambda_\mathrm{TN-}$ enforcing single-valued layers by forbidding leaf drift and guaranteeing integrability.} Where science demands control of specific curvatures, different strategies will be needed.

\section{Acknowledgments}
We gratefully acknowledge conversations and feedback from Dr. Leïla Perié, Dr. Jason Cosgrove, Dr. Melody Lim, and Dr. Erich Mueller. JZK was supported by the Bethe/KIC/Wilkins post-doctoral fellowship, the Mong Neurotech post-doctoral fellowship, and the Eric and Wendy Schmidt AI in Science postdoctoral fellowship: a program of Schmidt Sciences, LLC. JZK, together with IC, was also supported in part by the NIH National Institute of Arthritis and Musculoskeletal and Skin Diseases (5R21AR083064-02) and the Air Force Office of Scientific Research (FA9550-23-1-0722). JJW, PM, AL and EN acknowledge support from INCa (INCa-ITMO-53734 and SiRIC grant INCa-DGOS-4654), Fondation ARC pour la Recherche sur le Cancer (ARCMD-DOC2024010007804), and the Arceci Innovation Award from Fight Kids Cancer and the St Baldrick's Foundation.
This work received financial support from ITMO Cancer of Aviesan within the framework of the 2021-2030 Cancer Control Strategy, on funds administered by Inserm. JPS was supported by NSF DMR-2327094.

\section{References}
\bibliography{references}

\end{document}